\documentclass{article}
\usepackage{iclr2027_conference,times}

\usepackage{amsmath,amsfonts,bm}

\def\eqref#1{equation~\ref{#1}}

\def\1{\bm{1}}

\DeclareMathAlphabet{\mathsfit}{\encodingdefault}{\sfdefault}{m}{sl}
\SetMathAlphabet{\mathsfit}{bold}{\encodingdefault}{\sfdefault}{bx}{n}

\usepackage{graphicx}
\usepackage{booktabs}
\usepackage{multirow}
\usepackage{array}
\usepackage{amssymb}
\usepackage{xcolor}
\usepackage{caption}
\usepackage{wrapfig}
\usepackage{needspace}
\usepackage{url}
\usepackage{hyperref}

\title{CannyDrag: Unified Point, Line, and Region\\
       Drag Editing via canny Guidance}

\author{%
  \href{mailto:sidahuang2001@gmail.com}{Sida~Huang}\textsuperscript{1,2}\qquad
  \href{mailto:2022yl@mail.nwpu.edu.cn}{Yilan~Gao}\textsuperscript{2}\qquad
  \href{mailto:hyzhang98@gmail.com}{Hongyuan~Zhang}\textsuperscript{3,}%
  \thanks{Correspondence to
    \href{mailto:hyzhang98@gmail.com}{\nolinkurl{hyzhang98@gmail.com}} and
    \href{mailto:xuelong_li@ieee.org}{\nolinkurl{xuelong_li@ieee.org}}.}\qquad
  \href{mailto:xuelong_li@ieee.org}{Xuelong~Li}\textsuperscript{1,}\footnotemark[1]\\
  \textsuperscript{1}\,Institute of Artificial Intelligence (TeleAI), China Telecom\\
  \textsuperscript{2}\,School of Artificial Intelligence, OPtics and ElectroNics (iOPEN),\\
  \phantom{\textsuperscript{2}\,}Northwestern Polytechnical University\\
  \textsuperscript{3}\,The University of Hong Kong}

\hypersetup{
  bookmarksnumbered=true,
  pdfdisplaydoctitle=true,
  pdftitle={CannyDrag: Unified Point, Line, and Region Drag Editing via canny Guidance},
  pdfauthor={Sida Huang, Yilan Gao, Hongyuan Zhang, Xuelong Li}
}

\iclrfinalcopy

\begin{document}
\begingroup
  \hypersetup{pdfborder={0 0 0}}
  \maketitle
\endgroup
\lhead{Preprint}

\begin{figure}[!ht]
    \centering
    \includegraphics[width=\linewidth]{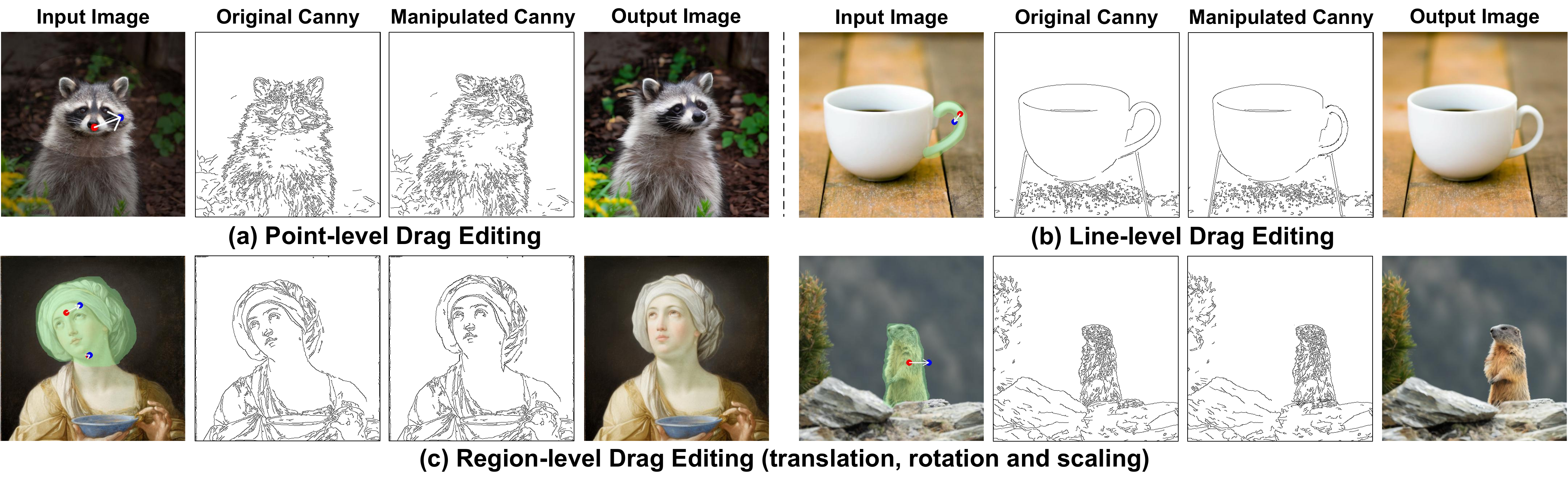}
    \caption{
    CannyDrag enables unified point-, line-, and region-level drag editing by applying task-specific transformations to the canny map.
    The transformed canny condition provides explicit structural guidance for (a) local deformation, (b) curve bending, and (c) similarity transformation, including translation, rotation, and scaling.
    }
    \label{fig:teaser}
\end{figure}

\pdfbookmark[1]{Abstract}{abstract}
\begin{abstract}
As generative models continue to advance, precise spatial controllability in image editing remains an important challenge. Drag-based image editing aims to control spatial changes through handle-target point pairs. However, existing drag-based editing suffers from ambiguity: the same sparse point-pair instruction can lead to different spatial editing results. This ambiguity arises from two related factors. At the instruction level, a point displacement specifies only the motion of the handle point, leaving the behavior of nearby content unspecified. At the supervision level, motion supervision is restricted to local neighborhoods around handle points and imposes limited constraints on surrounding regions. Motivated by this observation, we propose CannyDrag, which represents drag instructions with task-specific canny maps and incorporates them into inversion and progressive denoising for structural guidance beyond local point neighborhoods. The framework first supports point-level local deformation, line-level curve bending, and region-level similarity transformation, thereby refining ambiguous drag instructions into explicit editing objectives. We further construct DragBench-Line and DragBench-Region for evaluating curve bending and similarity transformation, respectively. Qualitative and quantitative experiments demonstrate the effectiveness of CannyDrag. \mbox{Code is available at \url{https://github.com/HHHHStar/CannyDrag}.}
\end{abstract}

\section{Introduction}

Diffusion models have become a common foundation for image synthesis and editing~\citep{latentdiffusion,SDEdit}, enabling flexible control over image content.

\begin{wrapfigure}[23]{R}{0.4\linewidth}
    \centering
    \includegraphics[width=\linewidth]{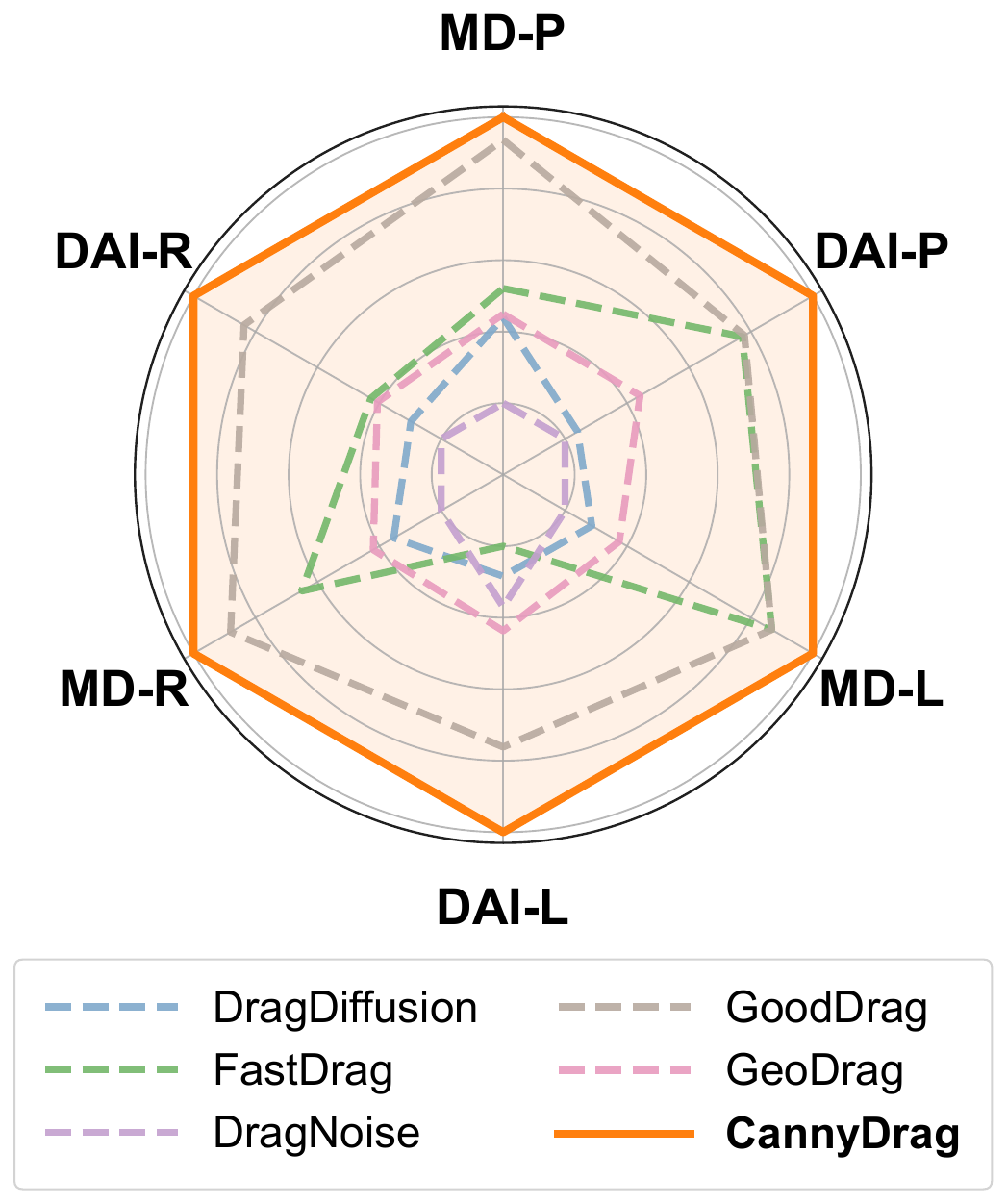}
    \caption{Overall drag-editing performance across three task types.
    P/L/R denote point-, line-, and region-level drag editing, respectively.
    DAI averages DAI$_1$, DAI$_{10}$, and DAI$_{20}$.}
    \label{fig:radar}
\end{wrapfigure}

Image editing can be guided by text prompts~\citep{InstructPix2Pix,prompt2prompt}, spatial layouts~\citep{GLIGEN,CreatiLayout,Laytrol}, or image references~\citep{ControlNet,IPAdapter}, each offering a different form of semantic or structural guidance.
Nevertheless, these forms of guidance provide limited control over the precise spatial changes of specific visual elements.

Drag-based image editing specifies handle-target point pairs to move the corresponding visual content toward the target locations while preserving the plausibility of the remaining image.
DragGAN first established this task for GAN-based models, where motion supervision constrains local feature movement while point tracking iteratively updates handle positions~\citep{DragGAN}.
Diffusion-based methods extend this task to multi-step denoising through inversion-based initialization and latent optimization~\citep{DragDiffusion,GoodDrag}.
Subsequent studies further advance drag-based editing in efficiency and controllability~\citep{FreeDrag,StableDrag,DragNoise,FastDrag,DragText,GeoDrag}.

\begin{figure}[!t]
    \centering
    \includegraphics[width=0.99\linewidth]{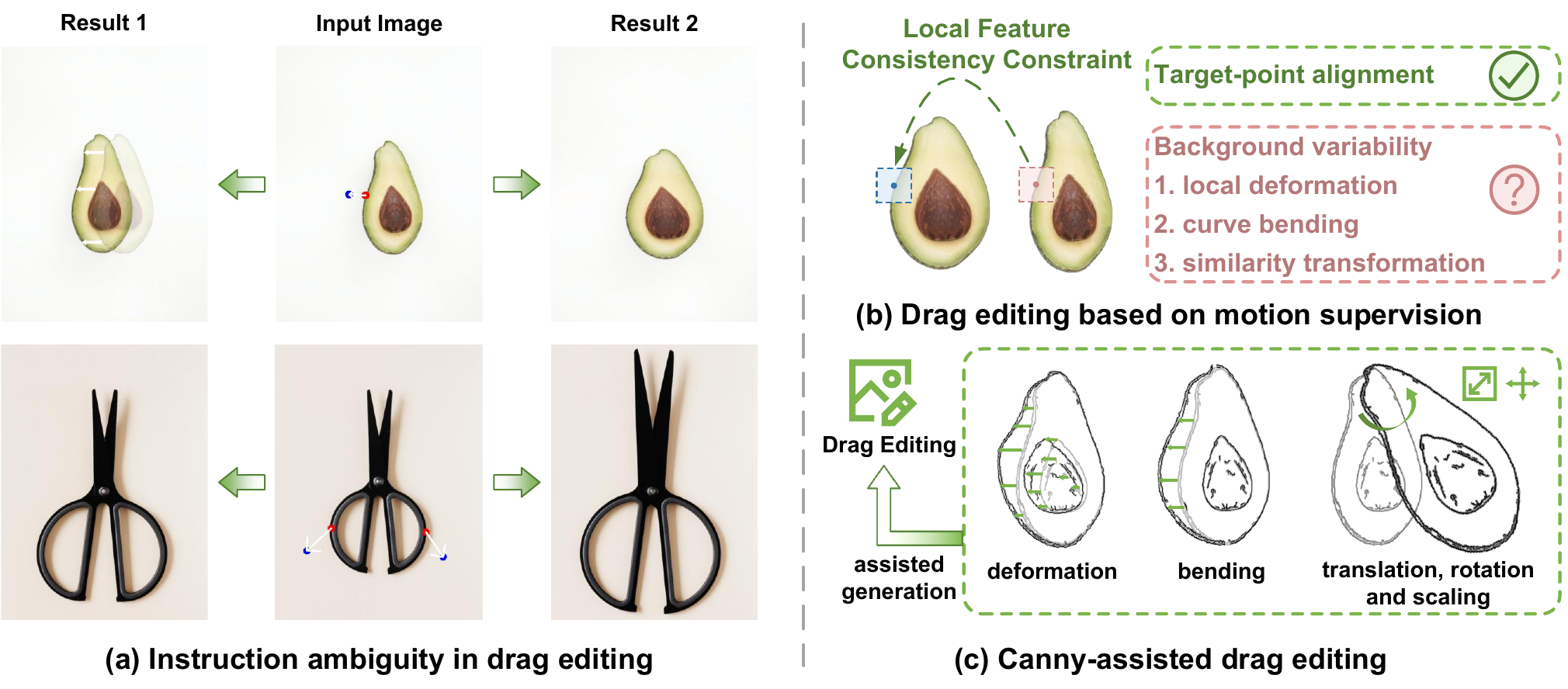}
    \caption{
    Ambiguity in point-based drag editing and our canny-assisted solution.
    (a) Sparse point pairs may correspond to different spatial editing intentions.
    (b) Local motion supervision mainly constrains neighborhoods around handle points, leaving surrounding regions weakly specified.
    (c) CannyDrag transforms the canny map according to the intended point, line, or region edit and uses it as structural guidance.
    }
    \label{fig:motivation}
\end{figure}

Despite these advances, existing drag-based methods still suffer from spatial editing ambiguity.
At the instruction level, as illustrated in Figure~\ref{fig:motivation}(a), a given handle-target displacement may correspond to different editing intentions, including local deformation, curve bending, or similarity transformation.
Point-pair instructions specify the displacement of selected points while leaving the intended motion of surrounding pixels unspecified.
At the supervision level, the motion-supervision formulation in Eq.~(\ref{app:eq:motion_supervision}) restricts feature matching to local neighborhoods around each handle point, while the behavior of surrounding regions is largely determined by the model's generative prior.
Such \textbf{instruction ambiguity} and \textbf{spatial constraint incompleteness} may lead to a mismatch between the resulting edit and the intended manipulation.

To alleviate this limitation, we propose CannyDrag, a canny-guided drag editing framework that provides task-specific canny conditions for explicit structural guidance.
\textbf{For instruction ambiguity}, we further extend drag editing to three task types: point-level local deformation, line-level curve bending, and region-level similarity transformation (Figure~\ref{fig:teaser}).
Based on the sparse point-pair instructions, the original canny map is manipulated according to the selected task, providing explicit spatial constraints and an interpretable representation that users can inspect and refine interactively.
\textbf{For spatial constraint incompleteness}, the canny condition is incorporated into the diffusion model during inversion and multi-step denoising, providing broader structural guidance beyond local point neighborhoods.
The original canny map helps preserve the source structure during inversion, while the manipulated canny map is progressively updated during denoising to guide the intended edit.
Existing point-level benchmarks cannot fully assess continuous line deformation or coherent region transformation.
For systematic evaluation, we construct DragBench-Line and DragBench-Region by extending DragBench with annotations for line-level and region-level editing.
These extensions enable unified evaluation across point-, line-, and region-level drag editing.

Our contributions are summarized as follows:
\begin{itemize}
    \item We propose CannyDrag, the first drag-editing framework that progressively manipulates canny maps as task-specific structural conditions. The original canny map supports structure-preserving inversion, while its progressive transformation guides the denoising trajectory toward the intended spatial edit.
    \item CannyDrag provides a unified and practical framework for point-level local deformation, line-level curve bending, and region-level similarity transformation. All three tasks share the same diffusion backbone.
    \item We formalize the three drag-editing tasks and construct DragBench-Line and DragBench-Region for evaluating curve bending and similarity transformation, respectively.
\end{itemize}

\section{Related Work}

\subsection{Generative Image Editing}
Image editing has evolved with the development of image generation models~\citep{stylegan,latentdiffusion,AIFlow,AIFlowNetworkEdge}.
Early editing methods~\citep{stylegan, stylegan2, styleclip, DragGAN} are primarily based on GAN architectures~\citep{gan,cgan,gan_t2i}.
In recent years, image editing methods based on diffusion models~\citep{DDPM, DDIM} and flow-based models~\citep{flow_matching,rectified_flow,RectifiedNoise,DiffusionFlowSurvey} have shown better performance in fidelity and controllability.
Training-free methods~\citep{SDEdit,prompt2prompt} achieve image editing without additional training by using inversion and attention replacement on frozen diffusion models.
Pretrained models can be adapted to new data for both visual recognition~\citep{PiNI,qiao2026bidirectional,RobotVisionSurvey} and image editing~\citep{NullTextInversion,DiffusionCLIP,DreamBooth}.
For text-guided or subject-driven editing, test-time optimization (TTO) adjusts model parameters or embeddings.
To alleviate the computational burden during inference, several methods~\citep{InstructPix2Pix,IPAdapter,ICEdit} learn editing or conditioning capabilities in advance, avoiding per-instance optimization.
Beyond task-specific editing models, recent multi-task or unified frameworks~\citep{EmuEdit,OmniGen,FluxKontext} further integrate diverse editing and generation tasks into a single model.
However, these methods primarily focus on semantic-level editing and provide limited explicit spatial controllability.
Layout-driven methods~\citep{GLIGEN,CreatiLayout,Laytrol} provide control over the spatial positions and arrangements of multiple objects, while drag-based methods enable pixel-level spatial control.

\subsection{Drag-based Image Editing}
Drag-based image editing aims to move the visual content around user-specified source points toward corresponding target points, while preserving the visual plausibility and semantic consistency of the original image.
DragGAN~\citep{DragGAN} proposes motion supervision and point tracking, which establish an effective paradigm for this task and inspire subsequent studies.
Building on this paradigm, DragDiffusion~\citep{DragDiffusion} extends drag-based editing from GANs to diffusion models by optimizing inverted noisy latents at the initial timestep.
Compared with GANs, diffusion models generate images through multi-step denoising, while DragDiffusion does not further supervise the positions of points in subsequent timesteps.

Based on this observation, GoodDrag~\citep{GoodDrag} performs supervised optimization over multiple timesteps, improving editing fidelity and stability.
Other studies further improve this paradigm from different aspects, including tracking reliability~\citep{FreeDrag,StableDrag}, latent optimization choices~\citep{DragNoise}, text guidance~\citep{CLIPDrag,DragText}, and 3D geometry guidance~\citep{GeoDrag}.
Despite these advances, most motion supervision losses are restricted to local neighborhoods around target points and lack holistic guidance.
FastDrag~\citep{FastDrag} constructs a latent warpage field within the mask to relocate noisy latents in one step, thereby improving editing efficiency.
RegionDrag~\citep{RegionDrag} and Inpaint4Drag~\citep{Inpaint4Drag} enable region-level dragging through latent-level pasting or pixel-space warping, but lack the ability to explicitly control complex scaling, rotation, and non-rigid deformation.
In this paper, we distinguish drag instructions into point, line, and region forms, allowing the editing process to better align with user intentions.

\section{CannyDrag}
\label{subsec_canny_guided_drag}

\begin{figure}[!t]
    \centering
    \includegraphics[width=\linewidth]{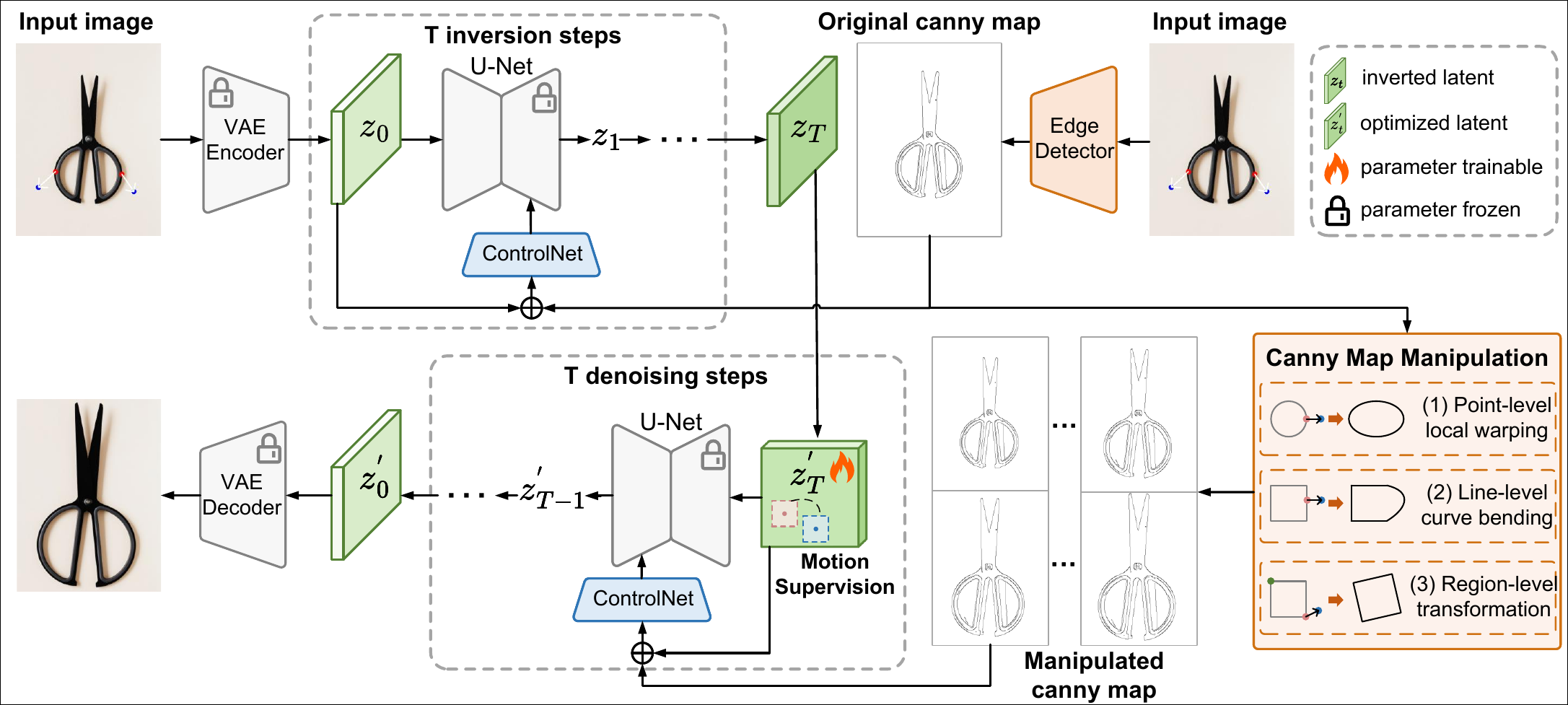}
    \caption{Inference pipeline of CannyDrag.
    The canny-based control is introduced into both inversion and denoising to ensure faithful image reconstruction.
    The canny map used in the denoising stage is modified according to different drag intentions.
    The modified canny maps then provide structural guidance for the subsequent denoising process.}
    \label{fig:method}
\end{figure}

\subsection{Ambiguity in Point-based Dragging}

Although drag-based editing has been widely adopted for its concise and interactive editing paradigm, point-pair instructions still suffer from ambiguous editing intentions.
As illustrated in Figure~\ref{fig:motivation}(a), under the same editing instruction, existing drag-based editing methods may produce different results.
The movement from the source point to the target point may drive the deformation of surrounding pixels or move the object as a whole.
This ambiguity burdens users with repeated stochastic trials to obtain the desired result, while providing no explicit channel to further communicate their editing intentions to the model.

The motion-supervision objective in Eq.~(\ref{app:eq:motion_supervision}) helps explain this limitation.
In the equation, the objective matches features in the source local region $\Omega(\mathbf{h}_i^k,r_1)$ with those in the shifted region $\Omega(\mathbf{h}_i^k+\mathbf{d}_i^k,r_1)$.
This constraint can ensure feature matching within the point neighborhood, while the remaining regions largely rely on the model's own generative prior for completion.
The model has to infer one possible editing intention associated with the point movement.
Therefore, the ambiguity arises from two aspects: the inherent uncertainty of point-pair drag instructions and insufficient constraints over surrounding regions.

To address these two issues, we refine task categories and introduce an extra conditional constraint.
For task categorization, we categorize the editing task into finer-grained types, including point-level local deformation, line-level curve bending, and region-level similarity transformation.
This categorization provides a clearer task distinction and alleviates the inherent uncertainty of point-pair drag instructions.
For the conditional constraint, we introduce the canny map to provide explicit structural information.
As shown in Figure~\ref{fig:motivation}(c), different transformations are applied to the canny map according to the categorized task type, and the transformed canny map guides the generation process.
Despite being a weak structural condition, the canny map introduces image-level constraints that help clarify editing intentions.

\subsection{Pipeline of CannyDrag}

\paragraph{Overview.}

As shown in Figure~\ref{fig:method}, CannyDrag organizes the inference process through canny-guided structural conditioning.
Prior to inference, the denoising UNet and ControlNet~\citep{ControlNet} are fine-tuned on the input image and canny map, enabling the model to better preserve the source subject under canny-based control.
During inversion, the source image is inverted under the guidance of the original canny map to obtain an inverted latent that can faithfully reconstruct the input image after denoising.
After inversion, a sub-task is selected according to the editing intention, which determines how the original canny map is manipulated.
These sub-tasks include point-level local warping, line-level curve bending, and region-level similarity transformation, as detailed in Sec.~\ref{subsec_task_specific_canny}.
The manipulated canny maps at different denoising timesteps are then fed into ControlNet, guiding the denoising process to follow the target structure.
In this way, the sparse drag instruction is converted into a task-specific structural condition, ensuring that the denoising process follows the overall~editing~intention.

\paragraph{Canny-guided inversion.}

By leveraging noise~\citep{PositiveIncentiveNoise,VPN}, diffusion models establish a progressive trajectory for image synthesis and editing.
Standard DDIM inversion obtains a latent that can reconstruct the source image along the text-conditioned trajectory, while introducing the canny condition during denoising would break this reversible trajectory.
To maintain reversibility, we introduce the canny condition into the inversion stage as well.
Specifically, we first extract the original canny condition from the input image:
\begin{equation}
\mathbf{c}_{\mathrm{e}}^{0}=\mathcal{E}(I_0),
\end{equation}
where $\mathcal{E}$ denotes the edge detector and $\mathbf{c}_{\mathrm{e}}^{0}$ is the original canny condition.
Starting from the VAE latent $\mathbf{z}_0$, the inversion process then maps the image latent toward $\mathbf{z}_T$ under both the text condition $\mathbf{c}_{\mathrm{t}}$ and the canny condition $\mathbf{c}_{\mathrm{e}}^{0}$.
At the selected inversion steps, the noise prediction is computed by $\epsilon_{\theta,\phi}\left(\mathbf{z}_t,t,\mathbf{c}_{\mathrm{t}},\mathbf{c}_{\mathrm{e}}^{0}\right)$, where $\theta$ and $\phi$ denote the parameters of the denoising U-Net and ControlNet, respectively.
This prediction $\epsilon_{\theta,\phi}$ is then applied to the DDIM inversion update in Eq.~(\ref{app:eq:ddim_inversion}).
In practice, we apply canny guidance to high-noise inversion steps, where coarse spatial structures are primarily established.

\paragraph{Progressive canny-guided denoising.}
\label{para_progressive_canny_denoising}
To introduce explicit structure-level constraints, we manipulate the original canny map $(\mathbf{c}_{\mathrm{e}}^{0})$ according to the drag instruction and feed the transformed canny map $\mathbf{c}_{\mathrm{e}}^{t}$ into ControlNet during denoising.
As shown in Figure~\ref{fig:method}, the corresponding manipulation is performed progressively along timestep $t$, which provides a sequence of intermediate structural conditions and avoids abrupt geometry changes caused by one-step warping.
This manipulation is instantiated differently for point, line, and region tasks, as detailed in Sec.~\ref{subsec_task_specific_canny}.

Specifically, let $\tau\in\{\mathrm{point},\mathrm{line},\mathrm{region}\}$ denote the task type and $T_{\mathrm{c}}$ the total number of progressive canny manipulation steps.
The manipulation progress is defined as $\rho(t)=(T-t+1)/T_{\mathrm{c}}$.
The dragged-area mask is denoted by $A_{\tau}$, with $A_{\mathrm{line}}$ and $A_{\mathrm{region}}$ specifying the line and region areas, respectively; this term is omitted for point-level dragging.
The manipulated canny condition is~defined~as
\begin{equation}
\mathbf{c}_{\mathrm{e}}^{t}
=
\mathcal{G}_{\tau}
\left(
\mathbf{c}_{\mathrm{e}}^{0};
\rho(t), \mathcal{P}, M, A_{\tau}
\right),
\end{equation}
where $\mathcal{G}_{\tau}$ denotes the task-specific geometric manipulation function on the canny map.
With this transformed canny condition $\mathbf{c}_{\mathrm{e}}^{t}$, the noise prediction is computed as $\epsilon_{\theta,\phi}(\mathbf{z}_t,t,\mathbf{c}_{\mathrm{t}},\mathbf{c}_{\mathrm{e}}^{t})$.
During the initial denoising steps, we optimize the latent by motion supervision in Eq.~(\ref{app:eq:motion_supervision}) and update the handle positions by point tracking in Eq.~(\ref{app:eq:point_tracking}).
For point-level editing, latent optimization can continue after canny guidance ends.

\subsection{Task-Adaptive canny Mapping}
\label{subsec_task_specific_canny}

The mapping function $\mathcal{G}_{\tau}$ is instantiated by drag type $\tau\in\{\mathrm{point},\mathrm{line},\mathrm{region}\}$ to produce task-specific canny transformations.
Given the handle-target point pairs $\mathcal{P}=\{(\mathbf{h}_i,\mathbf{g}_i)\}_{i=1}^{N}$, each pair provides a displacement vector $\mathbf{d}_i=\mathbf{g}_i-\mathbf{h}_i$.
For a binary canny edge map $\mathbf{c}_{\mathrm{e}}$, its edge-pixel set is written as $\mathcal{S}(\mathbf{c}_{\mathrm{e}})=\{\mathbf{p}\mid \mathbf{c}_{\mathrm{e}}(\mathbf{p})=1\}$.
The transformed edge-pixel set at timestep $t$ is denoted by $\mathcal{S}_{\tau}^{t}$.
Since canny maps are binary, we avoid directly interpolating their pixel values. Instead, each task-specific mapping explicitly moves edge pixels and reconnects adjacent source pixels to form a valid binary canny condition.
The following paragraphs describe how $\mathcal{S}_{\tau}^{t}$ is constructed for point, line, and region dragging.

\paragraph{Point-level mapping with local warping.}

For point-level dragging, the editable mask $M$ defines the region affected by the drag instruction.
Following the latent warpage field design~\citep{FastDrag}, sparse point displacements are propagated to each canny pixel coordinate $\mathbf{p}$ satisfying~\mbox{$M(\mathbf{p})=1$}:
\begin{equation}
\mathbf{v}_{\mathrm{point}}(\mathbf{p})
=
\sum_{i=1}^{N} w_i(\mathbf{p})\lambda_i(\mathbf{p})\mathbf{d}_i.
\end{equation}
The weight $w_i(\mathbf{p})$ gives the relative contribution of the $i$-th handle among all $N$ handles, and $\lambda_i(\mathbf{p})$ serves as a distance-based attenuation factor.
FastDrag~\citep{FastDrag} computes this attenuation with a circumscribed circle, whereas CannyDrag follows the actual mask boundary to better fit irregular editable regions.
The detailed computation of $w_i(\mathbf{p})$ and $\lambda_i(\mathbf{p})$ is provided in Appendix~\ref{subsec:mask_boundary_lwf}.
The progressive point-level edge set at timestep $t$ is then written as
\begin{equation}
\mathcal{S}_{\mathrm{point}}^{t}
=
\left\{
\mathbf{p}+\rho(t)\mathbf{v}_{\mathrm{point}}(\mathbf{p})
\mid
\mathbf{p}\in\mathcal{S}(\mathbf{c}_{\mathrm{e}}^{0}),\ M(\mathbf{p})=1
\right\}.
\end{equation}
Adjacent source pixels are reconnected to preserve canny edge continuity.

\paragraph{Line-level mapping with curve bending.}

For line-level dragging, the dragged-area mask $A_{\mathrm{line}}$ indicates the pixels covered by the annotated line area.
The line is first reduced to an ordered centerline $\boldsymbol{\gamma}(s):[0,1]\rightarrow\mathbb{R}^{2}$, where $s$ is the normalized arc-length coordinate.
Each handle point $\mathbf{h}_i$ is projected onto the centerline by
\begin{equation}
s_i
=
\arg\min_{s\in[0,1]}
\|\boldsymbol{\gamma}(s)-\mathbf{h}_i\|_2 .
\end{equation}
The displacement along the centerline is obtained by spline interpolation over the projected \mbox{control points}:
\begin{equation}
\mathbf{u}_{t}(s)
=
\operatorname{Spline}
\left(
\{(s_i,\rho(t)\mathbf{d}_i)\}_{i=1}^{N}\cup\{(0,\mathbf{0}),(1,\mathbf{0})\}
\right).
\end{equation}
Each tuple contains a centerline coordinate and its displacement vector; the additional tuples $(0,\mathbf{0})$ and $(1,\mathbf{0})$ impose zero displacement at the two endpoints of the annotated line.
The target centerline at timestep $t$ is defined as $\boldsymbol{\gamma}_{t}(s)=\boldsymbol{\gamma}(s)+\mathbf{u}_{t}(s)$.
For an edge pixel $\mathbf{p}\in\mathcal{S}(\mathbf{c}_{\mathrm{e}}^{0})\cap A_{\mathrm{line}}$, its nearest centerline coordinate is
\begin{equation}
s(\mathbf{p})=
\arg\min_{s\in[0,1]}
\|\boldsymbol{\gamma}(s)-\mathbf{p}\|_2 .
\end{equation}
The relative offset between $\mathbf{p}$ and its nearest centerline point is
\begin{equation}
\Delta_{\mathrm{line}}(\mathbf{p})
=
\mathbf{p}-\boldsymbol{\gamma}(s(\mathbf{p})).
\end{equation}
The line-level transformed edge set is therefore
\begin{equation}
\mathcal{S}_{\mathrm{line}}^{t}
=
\left\{
\boldsymbol{\gamma}_{t}(s(\mathbf{p}))
+
\Delta_{\mathrm{line}}(\mathbf{p})
\mid
\mathbf{p}\in\mathcal{S}(\mathbf{c}_{\mathrm{e}}^{0})\cap A_{\mathrm{line}}
\right\}.
\end{equation}
This mapping bends the line according to the control points while preserving the local offset of edge pixels around the centerline.
Similar to point-level mapping, adjacent source pixels are reconnected to preserve edge continuity.

\paragraph{Region-level mapping with similarity transformation.}

For region-level dragging, $A_{\mathrm{region}}$ denotes the user-specified dragged area, and the canny edges inside this area are transformed as a coherent structure.

At timestep $t$, the target position of each control point is interpolated as $\mathbf{h}_i+\rho(t)\mathbf{d}_i$.
CannyDrag estimates a partial affine transformation from the original control points to these \mbox{interpolated positions}:
\begin{equation}
(\alpha_t^{*},\mathbf{R}_t^{*},\mathbf{b}_t^{*})
=
\arg\min_{\alpha,\mathbf{R},\mathbf{b}}
\sum_{i=1}^{N}
\left\|
\alpha\mathbf{R}\mathbf{h}_i+\mathbf{b}
-
\left(\mathbf{h}_i+\rho(t)\mathbf{d}_i\right)
\right\|_2^2 .
\end{equation}
This partial affine form corresponds to a global similarity transform, where $\alpha$ represents uniform scaling, $\mathbf{R}$ represents rotation, and $\mathbf{b}$ represents translation.
When only one point pair is available, the transformation degenerates to a translation given by the corresponding point displacement.
With two non-degenerate point pairs, the partial affine transform is directly determined; with more point pairs, it is estimated by robust fitting.
The region-level transformed edge set is given by
\begin{equation}
\mathcal{S}_{\mathrm{region}}^{t}
=
\left\{
\alpha_t^{*}\mathbf{R}_t^{*}\mathbf{p}+\mathbf{b}_t^{*}
\mid
\mathbf{p}\in\mathcal{S}(\mathbf{c}_{\mathrm{e}}^{0})\cap A_{\mathrm{region}}
\right\}.
\end{equation}
Compared with independent point warping, this transformation keeps the selected region as a coherent unit, making it better suited for object-level movement, rotation, and resizing.

\section{Experiments}

\begin{figure}[t]
    \centering
    \includegraphics[width=\linewidth]{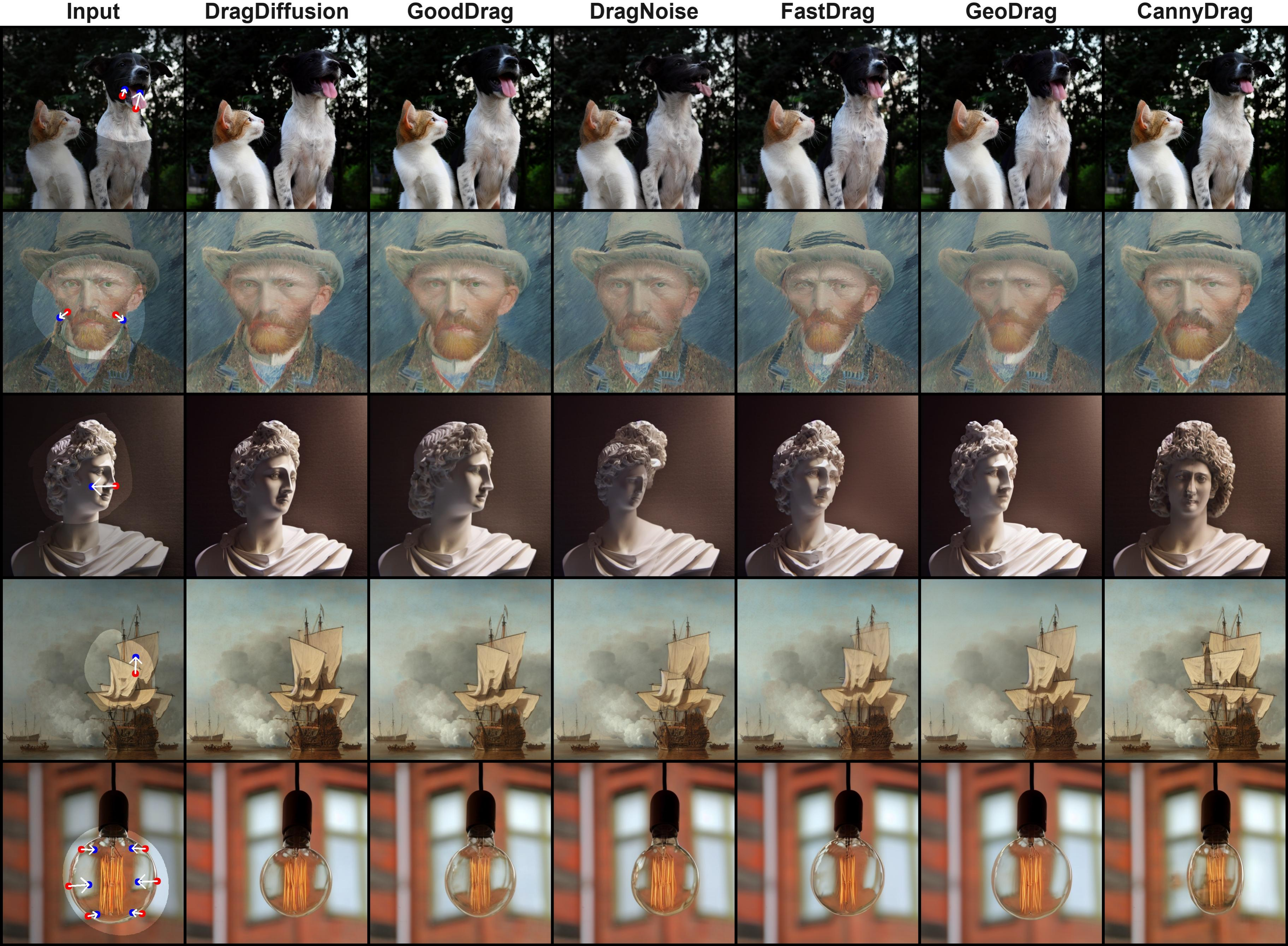}
    \caption{Qualitative results on point-level drag editing.
    The visual comparison demonstrates that CannyDrag achieves more accurate spatial editing and produces more plausible edits consistent with the intended manipulation.}
    \label{fig:point_visual}
\end{figure}

\subsection{Experimental Details}
All experiments are built on Stable Diffusion v1.5~\citep{latentdiffusion} with a ControlNet branch~\citep{ControlNet} for canny-conditioned denoising.
We adopt DragBench~\citep{DragDiffusion} for point-level evaluation and construct DragBench-Line and DragBench-Region to evaluate the two additional drag editing tasks, curve bending and similarity transformation, respectively.
We compare CannyDrag with representative drag-based image editing methods, including DragDiffusion~\citep{DragDiffusion}, FastDrag~\citep{FastDrag}, DragNoise~\citep{DragNoise}, \mbox{GoodDrag~\citep{GoodDrag}}, and GeoDrag~\citep{GeoDrag}.
Further implementation, benchmark construction, and evaluation details are provided in Appendix~\ref{app:experimental_details}.

\subsection{Qualitative Results}

Figure~\ref{fig:point_visual} compares the point-level editing results of CannyDrag with representative baselines.
As shown in the figure, CannyDrag provides more accurate spatial control and better translates sparse point pairs into coherent image-level edits.
As shown in the fourth and fifth rows, CannyDrag accurately straightens the sail and scales down the light bulb, respectively, demonstrating more precise editing control than competing methods.
Moreover, CannyDrag achieves the intended geometric transformations while preserving overall visual plausibility, as exemplified in the third row, where it produces a natural facial rotation that remains coherent with the rest of the image.
These advantages arise from the manipulated canny condition, which converts point movements into explicit structural changes and guides denoising beyond local control neighborhoods.

\begin{figure}[t]
    \centering
    \includegraphics[width=\linewidth]{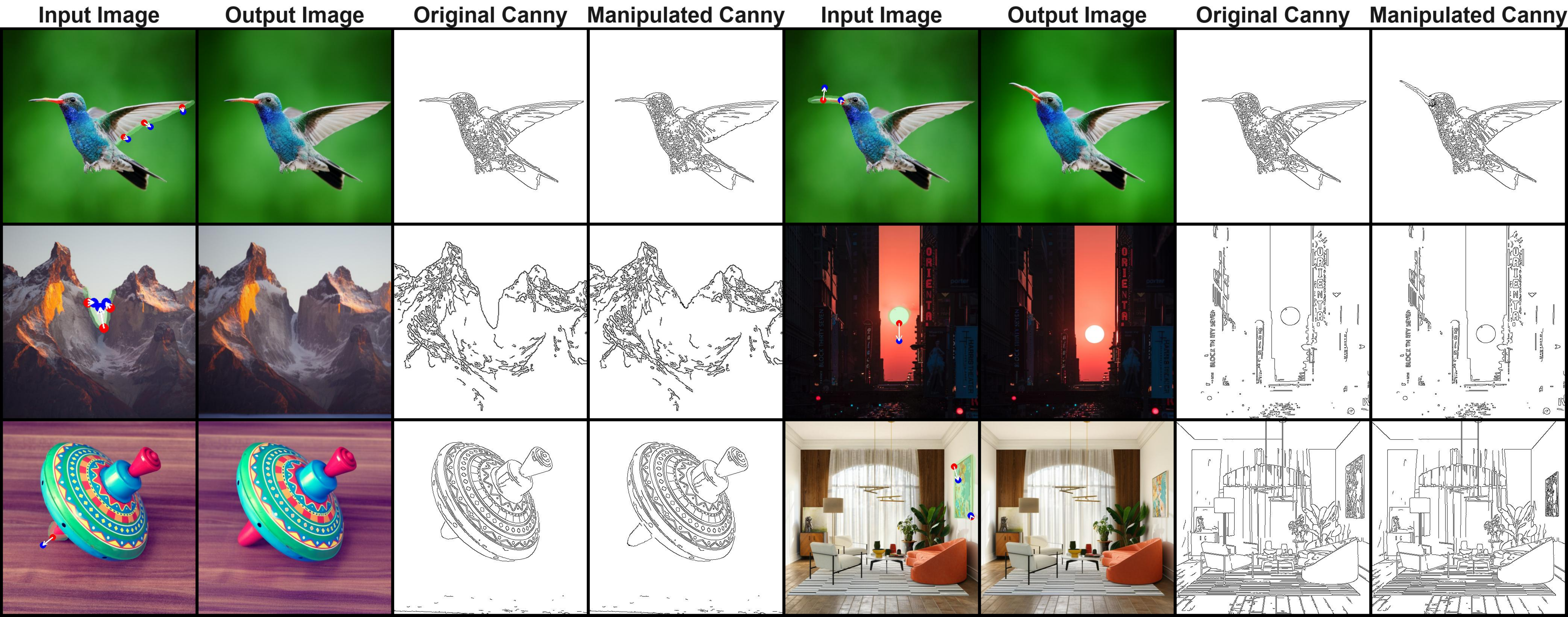}
    \caption{Qualitative results on curve bending (left) and similarity transformation (right).
    CannyDrag effectively bends continuous line structures and performs region-level translation, rotation, and scaling while faithfully preserving the surrounding content.}
    \label{fig:line_region_visual}
\end{figure}

\begin{figure}[t]
    \centering
    \includegraphics[width=\linewidth]{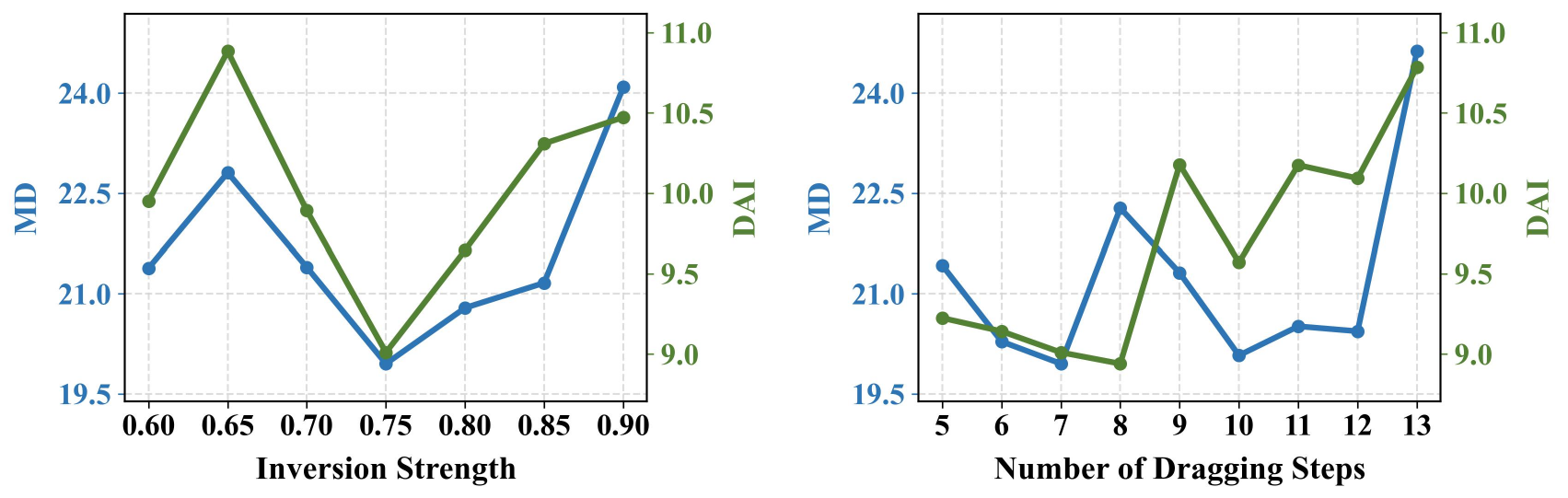}
    \caption{Ablation results for inversion strength and the number of dragging steps.}
    \label{fig:ablation_inversion_canny}
\end{figure}

Figure~\ref{fig:line_region_visual} presents the qualitative results of CannyDrag for curve bending and similarity transformation.
The left-side results show that CannyDrag smoothly bends continuous structures, such as the hummingbird wing, mountain contour, and spinning-top boundary, while maintaining structural continuity and preserving unrelated content.
Results on the right demonstrate coherent region-level translation, rotation, and scaling.
Through canny-guided intermediate feature interactions, sparse point pairs convey editing instructions more explicitly, enabling the model to better interpret the editing intent and produce coherent image-level transformations.
Unlike local point displacement, curve bending and similarity transformation require coordinated movement over continuous structures.
The manipulated canny map explicitly represents this coordination, preventing isolated control points from reaching their targets while the intervening structure remains inconsistent.

\begin{table}[t]
\centering
\setlength{\tabcolsep}{0pt}
\renewcommand{\arraystretch}{1.12}
\caption{
Quantitative comparison on DragBench. Lower MD/DAI is better and higher IF is better. DAI values are multiplied by 100.
}
\label{tab:dragbench_main}
\begin{tabular*}{\linewidth}{@{\extracolsep{\fill}}lccccc@{}}
\toprule
\textbf{Method} & \textbf{MD}$\downarrow$ & \textbf{DAI}$_{1}{\downarrow}$ & \textbf{DAI}$_{10}{\downarrow}$ & \textbf{DAI}$_{20}{\downarrow}$ & \textbf{IF}$\uparrow$ \\
\midrule
DragDiffusion~\citep{DragDiffusion} & 31.55 & 18.24 & 17.02 & 16.09 & 88.36 \\
DragNoise~\citep{DragNoise} & 36.51 & 18.69 & 17.54 & 16.41 & \textbf{90.07} \\
FastDrag~\citep{FastDrag} & 29.87 & 12.00 & 11.52 & 10.81 & 85.23 \\
GoodDrag~\citep{GoodDrag} & 21.27 & 12.55 & 11.16 & 10.40 & 86.26 \\
GeoDrag~\citep{GeoDrag} & 31.35 & 16.11 & 15.09 & 13.70 & 85.95 \\
\midrule
\textbf{CannyDrag (ours)} & \textbf{19.95} & \textbf{9.47} & \textbf{8.80} & \textbf{8.77} & 86.32 \\
\bottomrule
\end{tabular*}
\end{table}

\begin{table}[t]
\centering
\setlength{\tabcolsep}{0pt}
\renewcommand{\arraystretch}{1.12}
\caption{Quantitative comparison on DragBench-Line and DragBench-Region. Lower MD/DAI is better and higher IF is better. DAI values are multiplied by 1,000.}
\label{tab:dragbench_line_region}
\begin{tabular*}{\linewidth}{@{\extracolsep{\fill}}lccccc@{\hspace{1em}}ccccc@{}}
\toprule
\multirow{2}{*}{\textbf{Method}}
& \multicolumn{5}{c}{\textbf{DragBench-Line}}
& \multicolumn{5}{c}{\textbf{DragBench-Region}} \\
\cmidrule(lr){2-6}\cmidrule(lr){7-11}
& \textbf{MD}$\downarrow$ & \textbf{DAI}$_{1}{\downarrow}$ & \textbf{DAI}$_{10}{\downarrow}$ & \textbf{DAI}$_{20}{\downarrow}$ & \textbf{IF}$\uparrow$
& \textbf{MD}$\downarrow$ & \textbf{DAI}$_{1}{\downarrow}$ & \textbf{DAI}$_{10}{\downarrow}$ & \textbf{DAI}$_{20}{\downarrow}$ & \textbf{IF}$\uparrow$ \\
\midrule
DragDiffusion & 10.97 & 27.26 & 21.48 & 16.11 & 94.75 & 39.58 & 14.63 & 15.97 & 16.87 & \textbf{88.04} \\
FastDrag      & 8.61 & 27.90 & 22.31 & 16.63 & 93.34 & 28.40 & 13.70 & 14.62 & 14.84 & 86.38 \\
DragNoise     & 11.32 & 24.62 & 21.29 & 16.90 & 94.51 & 45.35 & 15.03 & 17.46 & 18.24 & 87.87 \\
GoodDrag      & 8.61 & 23.40 & 17.18 & 12.96 & \textbf{94.83} & 19.78 & 8.58 & 10.16 & 10.77 & 85.71 \\
GeoDrag       & 10.61 & 25.43 & 20.36 & 15.44 & 93.33 & 37.09 & 13.31 & 14.93 & 15.62 & 86.68 \\
\midrule
\textbf{CannyDrag (ours)} & \textbf{8.07} & \textbf{21.20} & \textbf{14.93} & \textbf{11.77} & 94.46 & \textbf{15.28} & \textbf{6.59} & \textbf{8.41} & \textbf{9.08} & 84.71 \\
\bottomrule
\end{tabular*}
\end{table}

\subsection{Quantitative Results}

Figure~\ref{fig:radar} summarizes spatial accuracy and local preservation across the three drag-editing tasks, showing the overall advantage of CannyDrag in MD and DAI.
On DragBench (Table~\ref{tab:dragbench_main}), CannyDrag achieves the best MD of $19.95$ and the lowest DAI values of $9.47$/$8.80$/$8.77$, with an IF of $86.32$, indicating accurate target positioning and well-controlled local changes.
For curve bending, it reduces MD by $6.3\%$ over the strongest baseline and consistently obtains the lowest DAI across all neighborhood radii (Table~\ref{tab:dragbench_line_region}), while the slightly lower IF reflects the structural changes required by this task.
On DragBench-Region, CannyDrag also achieves the best MD and DAI (Table~\ref{tab:dragbench_line_region}).
Since IF measures similarity to the source image, an intended transformation over a larger area can reduce IF even when the editing result is geometrically correct.
MD and DAI therefore provide complementary evidence of editing accuracy.
The consistent DAI improvements at all neighborhood radii further indicate that the gain extends beyond target-point alignment to the surrounding structure.
This trend supports the role of task-adaptive canny maps, whose broader structural guidance becomes increasingly important as the edit expands from a continuous line to a coherent region.

\subsection{Ablation Study}

We study the sensitivity of CannyDrag to the inversion strength and the number of progressive guidance steps using MD and DAI.
As shown in Figure~\ref{fig:ablation_inversion_canny}, the two factors exhibit non-monotonic effects: an inversion strength of $0.75$ achieves the best balance between spatial movement and source-image preservation, while increasing the dragging steps from $5$ to $7$ improves spatial accuracy.
Although $8$ steps slightly reduces DAI, its MD increases, and further steps lead to unstable performance.
The opposite trends of MD and DAI after seven steps suggest that prolonged guidance continues to preserve local correspondence but begins to over-constrain target displacement.
This explains why neither metric alone is sufficient for selecting the guidance duration.
Weaker inversion limits spatial movement, whereas stronger inversion reduces consistency with the source image.
A moderate guidance duration introduces structure progressively without over-constraining later denoising, indicating that the initial noise level and guidance duration jointly balance editability and preservation.
Accordingly, we set the inversion strength to $0.75$ and $T_{\mathrm{c}}=7$ for point-level drag editing.

\Needspace{10\baselineskip}
\section{Conclusion}
In this work, we propose CannyDrag for canny-guided drag-based image editing.
The framework transforms sparse point-pair instructions into task-specific canny maps for point-level local deformation, line-level curve bending, and region-level similarity transformation.
These maps are incorporated into inversion and progressive denoising to provide structural guidance beyond local point neighborhoods.
Experiments across the three task types demonstrate improved spatial accuracy while maintaining competitive image fidelity.
Future work will explore more complex non-rigid transformations and interactions among multiple objects.

\pdfbookmark[1]{References}{references}
\bibliography{references}
\bibliographystyle{iclr2027_conference}

\clearpage
\appendix
\section*{Appendix}

\section{Preliminaries}

\subsection{Diffusion-Based Image Editing}
Given an input image $I$, a pretrained text-to-image diffusion model maps it into a latent representation $\mathbf{z}_0$ through the VAE encoder~\citep{VAE}.
In the forward diffusion process, Gaussian noise is gradually added to $\mathbf{z}_0$ according to a predefined noise schedule~\citep{DDPM}:
\begin{equation}
\mathbf{z}_t = \sqrt{\alpha_t} \mathbf{z}_0 + \sqrt{1-\alpha_t}\epsilon, \quad \epsilon \sim \mathcal{N}(0,\mathbf{I}),
\end{equation}
The accumulated noise schedule is denoted by $\alpha_t$.
At each timestep $t$, the denoising network predicts the noise $\epsilon_\theta(\mathbf{z}_t,t,\mathbf{c}_{\mathrm{t}})$, with $\mathbf{c}_{\mathrm{t}}$ denoting the text condition.
The predicted noise is used to estimate the clean latent:
\begin{equation}
\hat{\mathbf{z}}_0 =
\frac{\mathbf{z}_t - \sqrt{1-\alpha_t}\epsilon_\theta(\mathbf{z}_t,t,\mathbf{c}_{\mathrm{t}})}
{\sqrt{\alpha_t}}.
\end{equation}
The scheduler then updates $\mathbf{z}_t$ toward a less noisy latent $\mathbf{z}_{t-1}$.
To edit a real image while preserving its original content, the clean latent $\mathbf{z}_0$ is first mapped to a noisy latent $\mathbf{z}_T$ by deterministic DDIM inversion~\citep{DDIM}.
This inversion can be viewed as reversing the DDIM sampling trajectory.
Following the DDIM update rule, the inversion step from $\mathbf{z}_t$ to $\mathbf{z}_{t+1}$ can be written as
\begin{equation}
\label{app:eq:ddim_inversion}
\mathbf{z}_{t+1} =
\sqrt{\alpha_{t+1}}\hat{\mathbf{z}}_0 +
\sqrt{1-\alpha_{t+1}}\epsilon_\theta(\mathbf{z}_t,t,\mathbf{c}_{\mathrm{t}}).
\end{equation}
The inverted latent $\mathbf{z}_T$ provides the initialization for the following denoising process, allowing real-image editing to start from a diffusion trajectory aligned with the input image.

\subsection{Drag-Based Editing Formulation}

Drag-based editing~\citep{DragGAN} moves specified content from handle points to target points while preserving image plausibility and consistency.
A drag instruction is represented by a set of handle-target point pairs $\mathcal{P}=\{(\mathbf{h}_i,\mathbf{g}_i)\}_{i=1}^{N}$, where $\mathbf{h}_i=(x_i^h,y_i^h)$ is the handle point selected on the source image and $\mathbf{g}_i=(x_i^g,y_i^g)$ is the corresponding target point.
Most drag-based methods~\citep{DragGAN,GoodDrag} decompose this task into motion supervision and point tracking, which are repeated for optimization iterations $k=1,\ldots,K$.

\subsection{Motion Supervision and Point Tracking}

\paragraph{Motion supervision.}
Motion supervision optimizes the latent representation by enforcing feature movement at each iteration.
DragDiffusion~\citep{DragDiffusion} performs this optimization at a selected timestep, whereas GoodDrag~\citep{GoodDrag} extends it to multiple denoising timesteps by alternating motion supervision and denoising.
Let $\mathbf{h}_i^k$ be the tracked handle position of the $i$-th point pair at iteration $k$, with $\mathbf{h}_i^0=\mathbf{h}_i$.
The intermediate feature extractor of the denoising U-Net is denoted by $F(\cdot)$, and $F_{\mathbf{x}}(\mathbf{z}_t^k)$ represents the feature at point $\mathbf{x}$ from latent $\mathbf{z}_t^k$.
For each current handle point $\mathbf{h}_i^k$, motion supervision encourages the feature patch around $\mathbf{h}_i^k$ to move toward $\mathbf{g}_i$.
The local motion vector at iteration $k$ is defined as $\mathbf{d}_i^k=\beta(\mathbf{g}_i-\mathbf{h}_i^k)/\|\mathbf{g}_i-\mathbf{h}_i^k\|_2$, where $\beta$ controls the step size.
The optimization objective is then defined as:
\begin{equation}
\label{app:eq:motion_supervision}
\mathcal{L}_{ms}^k(\mathbf{z}_t^k) =
\sum_{i=1}^{N} \sum_{\mathbf{q} \in \Omega(\mathbf{h}_i^k,r_1)}
\left\|
F_{\mathbf{q}+\mathbf{d}_i^k}(\mathbf{z}_t^k) -
\operatorname{sg}\left[F_{\mathbf{q}}(\mathbf{z}_t^k)\right]
\right\|_1
+
\lambda
\left\|
(\mathbf{1}-M)\odot\left(\mathbf{z}_{t-1}^k-\mathbf{z}_{t-1}^{\mathrm{ref}}\right)
\right\|_1
\end{equation}
In this equation, $\Omega(\mathbf{h}_i^k,r_1)=\{\mathbf{q}\mid \|\mathbf{q}-\mathbf{h}_i^k\|_\infty \le r_1\}$ is a local region.
The operator $\operatorname{sg}[\cdot]$ stops gradients on the source feature.
The latent $\mathbf{z}_{t-1}^k$ is denoised from $\mathbf{z}_t^k$, and $\mathbf{z}_{t-1}^{\mathrm{ref}}$ is the fixed latent from the unoptimized DDIM trajectory.
The binary editable mask $M$ satisfies $M(\mathbf{q})=1$ in the editable region and $M(\mathbf{q})=0$ elsewhere, and $\lambda$ weights background preservation.

\paragraph{Point tracking.}
After motion supervision, the tracked handle point may not be spatially aligned with the target point.
Point tracking therefore estimates $\mathbf{h}_i^{k+1}$ by matching features in the local region around $\mathbf{h}_i^k$:
\begin{equation}
\label{app:eq:point_tracking}
\mathbf{h}_i^{k+1} =
\mathop{\mathrm{argmin}}_{\mathbf{q} \in \Omega(\mathbf{h}_i^k,r_2)}
\left\|
F_{\mathbf{q}}(\mathbf{z}_t^{k+1}) - F_{\mathbf{h}_i^0}(\mathbf{z}_t^{\mathrm{ref}})
\right\|_1 .
\end{equation}
The set $\Omega(\mathbf{h}_i^k,r_2)=\{\mathbf{q}\mid \|\mathbf{q}-\mathbf{h}_i^k\|_\infty \le r_2\}$ defines the tracking region.
The minimization selects the point whose current feature is closest to the reference feature at the initial handle position.
This update provides the handle location for the next iteration, allowing motion supervision and point tracking to progressively move the handle points toward the targets.

\section{Implementation Details}

\subsection{Mask-Boundary LWF}
\label{subsec:mask_boundary_lwf}

Following FastDrag~\citep{FastDrag}, CannyDrag assigns each editable pixel an inverse-distance weight for blending the displacements of multiple handle points.
For a pixel $\mathbf{p}\in M$, the normalized weight of the $i$-th handle point is
\begin{equation}
w_i(\mathbf{p})=
\frac{\|\mathbf{p}-\mathbf{h}_i\|_2^{-1}}
{\sum_{j=1}^{N}\|\mathbf{p}-\mathbf{h}_j\|_2^{-1}}.
\end{equation}
Thus, the displacement at $\mathbf{p}$ is obtained by combining the handle displacements according to the same spatial weighting rule.
The difference lies in the attenuation factor $\lambda_i(\mathbf{p})$.
FastDrag estimates this factor from the intersection of the ray from $\mathbf{h}_i$ through $\mathbf{p}$ with a circumscribed circle around the editable region~\citep{FastDrag}.
CannyDrag instead follows this ray until it exits the actual editable mask; the exit point is denoted by $\mathbf{q}_i(\mathbf{p})$.
The mask-aware attenuation factor is then
\begin{equation}
\lambda_i(\mathbf{p})=
\frac{\|\mathbf{q}_i(\mathbf{p})-\mathbf{p}\|_2}
{\|\mathbf{q}_i(\mathbf{p})-\mathbf{h}_i\|_2}.
\end{equation}
This replacement adapts the displacement decay to irregular mask boundaries: pixels near a handle receive a larger portion of its displacement, while pixels close to the actual boundary receive less.
By contrast, the circumscribed-circle approximation may assign inappropriate attenuation to boundary-near pixels, causing excessive or insufficient displacement for irregular editable regions.

\section{Experimental Details}
\label{app:experimental_details}

\subsection{Implementation Settings}
All experiments are built on Stable Diffusion v1.5~\citep{latentdiffusion} with a ControlNet branch~\citep{ControlNet} for canny-conditioned denoising.
The canny map is extracted by the canny edge detector with low and high thresholds of $100$ and $200$ for hysteresis edge linking.
Before inference, LoRA fine-tuning is performed for each input image with rank $16$, learning rate $5\times10^{-4}$, and batch size $4$.
We use $50$ denoising steps and set the inversion strength to $0.75$.
For drag optimization, we set the latent learning rate to $0.02$, the background weight to $\lambda=0.1$, the motion supervision radius to $r_1=4$, and the tracking radius to $r_2=12$.
At each denoising step with latent optimization, we perform up to $10$ tracking rounds with at most $3$ latent updates per round.
For point-level drag editing, we optimize the latent for up to $10$ denoising steps and apply progressive canny guidance only during the first $T_{\mathrm{c}}=7$ steps.
For line- and region-level drag editing, we use the same duration for latent optimization and canny guidance, with $T_{\mathrm{c}}=15$ and $T_{\mathrm{c}}=10$, respectively.
We fine-tune LoRA for $70$, $80$, and $100$ steps for point-, line-, and region-level drag editing, respectively.

\Needspace{8\baselineskip}
\subsection{Benchmark Construction}
DragBench-Line and DragBench-Region are constructed by reannotating source images from DragBench~\citep{DragDiffusion} for line-level and region-level editing, respectively.
Each benchmark contains $100$ source images.
For point-level dragging, each sample follows the standard DragBench handle-target point-pair format.
For line-level dragging, the annotation additionally contains a line-area mask identifying the pixels belonging to the dragged line structure, together with control points and their target positions.
For region-level dragging, the annotation contains a closed region-area mask and control points defining the expected similarity transformation.
The editable mask $M$ is retained for background preservation, while the line-area mask $A_{\mathrm{line}}$ and region-area mask $A_{\mathrm{region}}$ specify the structure to be manipulated.
To evaluate the whole dragged structure rather than only sparse point controls, DragBench-Line samples $5$ auxiliary point pairs uniformly along the centerline arc length of $A_{\mathrm{line}}$.
DragBench-Region samples $10$ auxiliary point pairs inside $A_{\mathrm{region}}$ using coverage-based farthest-point sampling and maps them with the corresponding geometric transformation.

\subsection{Evaluation Settings}
Spatial accuracy and local preservation are evaluated by mean distance (MD) and the Dragging Accuracy Index (DAI), while image fidelity is measured by Image Fidelity (IF), defined as $1-\mathrm{LPIPS}$.
In the quantitative tables, DAI is multiplied by $100$ for DragBench and by $1{,}000$ for DragBench-Line and DragBench-Region.
The detected point is obtained by matching the DIFT feature~\citep{DIFT} of each source handle point in the edited image, and the metrics are computed from its distance to the corresponding target point and from local image changes.
Point-level evaluation uses the original DragBench point pairs, whereas line- and region-level evaluation uses the auxiliary point pairs to cover the annotated dragged area more comprehensively.
We compare against DragDiffusion~\citep{DragDiffusion}, FastDrag~\citep{FastDrag}, DragNoise~\citep{DragNoise}, GoodDrag~\citep{GoodDrag}, and GeoDrag~\citep{GeoDrag}.

\section{Additional Experimental Results}

\subsection{Component Ablations}
\label{app:component_ablations}

\begin{table}[!ht]
\centering
\setlength{\tabcolsep}{0pt}
\renewcommand{\arraystretch}{1.12}
\caption{Ablation of canny-related components on DragBench. Best values are in bold.}
\label{tab:canny_component_ablation}
\begin{tabular*}{\linewidth}{@{\extracolsep{\fill}}cccccccc@{}}
\toprule
\textbf{Canny} & \textbf{Conditioned} & \textbf{Progressive}
& \multirow{2}{*}{\textbf{MD}$\downarrow$}
& \multirow{2}{*}{\textbf{DAI}$_{1}{\downarrow}$}
& \multirow{2}{*}{\textbf{DAI}$_{10}{\downarrow}$}
& \multirow{2}{*}{\textbf{DAI}$_{20}{\downarrow}$}
& \multirow{2}{*}{\textbf{IF}$\uparrow$} \\
\textbf{condition} & \textbf{inversion} & \textbf{guidance} & & & & & \\
\midrule
$\times$ & $\times$ & $\times$ & 21.27 & 12.55 & 11.16 & 10.40 & 86.26 \\
$\checkmark$ & $\times$ & $\times$ & 21.02 & 10.85 & 9.55 & 8.95 & \textbf{87.10} \\
$\checkmark$ & $\checkmark$ & $\times$ & 20.70 & 10.45 & 8.93 & 8.85 & 86.96 \\
$\checkmark$ & $\checkmark$ & $\checkmark$ & \textbf{19.95} & \textbf{9.47} & \textbf{8.80} & \textbf{8.77} & 86.32 \\
\bottomrule
\end{tabular*}
\end{table}

We conduct sequential ablations on DragBench to evaluate the contributions of canny conditioning, canny-conditioned inversion, and progressive guidance (Table~\ref{tab:canny_component_ablation}).
Without progressive guidance, the final target canny map is applied throughout the denoising guidance interval.
The results show that canny conditioning improves spatial accuracy, while canny-conditioned inversion further reduces MD and DAI by incorporating structural guidance during inversion.
Compared with fixed canny guidance, progressive guidance achieves lower MD and DAI across all settings, supporting the benefit of gradually introducing geometric constraints during denoising.
The complete method achieves the best spatial accuracy while maintaining comparable image fidelity.

\clearpage
\subsection{Additional Qualitative Results}

\begin{figure}[!ht]
    \centering
    \includegraphics[width=\linewidth,height=.85\textheight,keepaspectratio]{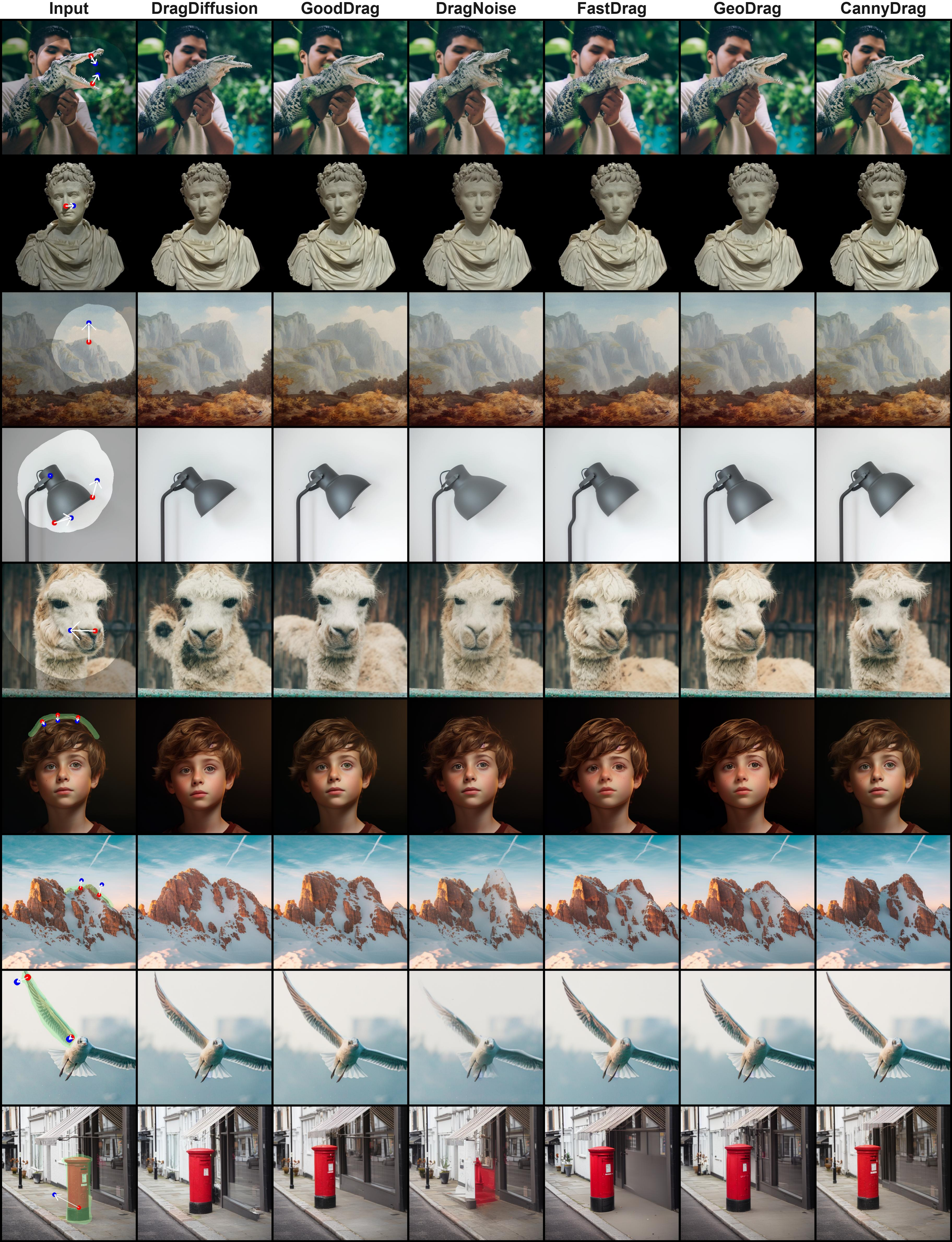}
    \caption{Additional qualitative comparisons across point-level drag editing (rows 1--5), line-level curve bending (rows 6--7), and region-level similarity transformation (rows 8--9).}
    \label{fig:appendix_visual}
\end{figure}

Figure~\ref{fig:appendix_visual} provides additional qualitative comparisons across the three drag-editing tasks.
Across these examples, CannyDrag demonstrates improved spatial precision, source-structure preservation, and background consistency.

\end{document}